\documentclass[12pt]{article}

\usepackage{newtxtext,newtxmath}

\usepackage{graphicx}

\usepackage[letterpaper,margin=1in]{geometry}
\usepackage{array}
\usepackage{tabularx}
\usepackage{booktabs}
\usepackage{threeparttable}
\usepackage{makecell}
\usepackage{graphicx}
\usepackage{rotating}
\usepackage{multirow}
\usepackage{xcolor}
\usepackage{caption}
\renewenvironment{abstract}
	{\quotation}
	{\endquotation}

\date{}

\makeatletter
\renewcommand{\fnum@figure}{\textbf{Figure \thefigure}}
\renewcommand{\fnum@table}{\textbf{Table \thetable}}
\makeatother

\usepackage{scicite}

\usepackage{url}

\def\scititle{
    Beyond Redundancy: A Learned Rigid-Body Motion Prior as a Safety Net for Odometry
}
\title{\bfseries \boldmath \scititle}

\author{
	Wei~Chen$^{\dagger}$,
	Sheng~Liu$^{\dagger}$,
    ErWei~Yin$^{\ast}$\\
    \small wei.chen.ai@outlook.com \and
	\small$^\dagger$These authors contributed equally to this work and are listed in alphabetical order.
    }

\begin{document}

% Insert the title and author list
\maketitle

% Abstract, in bold (no references cited in the abstract)
\begin{abstract} \bfseries \boldmath
Robust trajectory estimation is crucial for autonomous robot localization under aggressive motion and unreliable sensing. Existing odometry systems often drift in dynamic environments, such as under illumination variations, in low-texture settings, or during aggressive maneuvers.
Classical redundancy-based methods struggle with unmodeled dynamic disturbances and transient total outages. In contrast, learning-based remedies often incur prohibitive latency and negative transfer that corrupts otherwise healthy front-ends. 
To address these challenges, we present MotionShield, a plug-and-play framework that learns the physics knowledge of rigid-body motion from healthy trajectories, requiring no sensor-specific retraining. 
At the core of MotionShield are: 1) a learning module that captures kinematics from prior motion; 2) a statistical consistency gate, which operates in two modes: under nominal conditions, it shields the estimator from inaccurate learned priors, 
and during sensor outages, it couples the prior with current estimation to make the trajectory estimation more robust. 
Extensive experiments on aerial, wheeled, and legged robots, wearable devices, and multi-modal front-ends across diverse environments demonstrate the effectiveness of MotionShield.
Our method suggests that the most reliable prior is not a specific modality, but the motion itself (the code will be released soon).
\end{abstract}

\noindent

\subsection*{INTRODUCTION}
Odometry, the ability of a robot to track its own motion, is fundamental to navigation, underpinning applications from AR/VR \cite{li2024rdvio} and autonomous driving to planetary exploration \cite{maimone2007twoyears}. However, in practice, performance hinges on the health of the sensing front-end: under illumination changes \cite{li2025illum}, aggressive device maneuvers \cite{sun2018stereo}, and geometric feature degradation \cite{zhang2024lviofusion}, as well as sensor disconnections, existing odometry systems suffer accuracy degradation or even unbounded drift, compromising robotic platform safety.
 
To address these failures, existing efforts fall into two camps: classical robust estimation, such as outlier rejection \cite{yang2020gnc} and resilient optimization \cite{sunderhauf2012switchable}, and, more recently, learning-based pipelines that exploit data-driven features \cite{teed2021droid, pan2024adaptivevio}. Both have substantially hardened odometry against sensor degradation. However, they share a common characteristic: robustness must be bought from the sensors, by filtering, fusing, or learning from their observations. When the observations cease altogether, there is nothing left to repair.

\subsubsection*{Zero-cost safety}
Existing methods improve odometry robustness at the cost of three aspects. 
First, computation: compensation modules used against sensor noise and interruptions are often too computationally and power-intensive for long-term operation \cite{chen2024inertialsurvey, wei2025botvio}. 
Second, time: these modules also introduce extra processing delay at every step, and during fast maneuvers such latency means the estimate lags behind the true motion, which is unsafe \cite{lee2020latency}. 
Third, and most seriously, contamination: when the environment changes, unreliable sources are still fused with reliable ones, which corrupts the subsequent optimization and the pose estimate \cite{song2023irvio, lai2025a2do}. In this case, the degradation is not just a loss of accuracy, but negative transfer: the added ``robustness'' module actually hurts the original system it was supposed to protect. This suggests that an ideal safety mechanism should have almost zero cost in all these aspects when everything works fine.

\subsubsection*{Surviving without perception}
Most existing odometry methods \cite{zhu2024multisensor, zheng2025fastlivo2, lin2024r3live}
are tightly coupled to multimodal fusion. They build robustness on dependence: the method is only as robust as the number of sensors it can still see. Indeed, redundancy
only borrows time: when one sensor fails, the system leans entirely on the others; when the last one fails, there is nothing left to lean on, which compromises localization
accuracy and robot safety.

\subsubsection*{Modality/platform generalization}
Beyond cost, another problem is that current methods are usually designed for specific sensor modalities or robot platforms \cite{zhu2024multisensor, ou2024legkilo, qiu2025airio}. For example, a method designed for VIO may not work for LiDAR-inertial odometry, because the two problems have very different observation models and noise characteristics \cite{qin2018vinsmono, xu2022fastlio2}. As a result, when a robot changes its sensor suite, or when the method is moved to another type of platform, such as from an aerial robot to a legged robot, the robustness design often needs to be rebuilt from scratch \cite{qiu2025airio, shen2026xionet}. This is clearly inefficient: in practice, robots use many different combinations of sensors \cite{zhu2024multisensor, zheng2025fastlivo2}, and new sensor types keep appearing \cite{noh2026garlileo}, so an approach that only works for specific modalities or specific platforms can hardly keep up. In other words, an ideal safety mechanism should be independent of sensor type and platform, so it can be reused wherever needed.

To address the first challenge of zero-cost safety, we introduce a gating mechanism that decouples the safety net from the odometry pipeline. 
The framework operates through two states: under nominal conditions, the safety net remains a bystander—the odometry pipeline runs exactly as it would without the safety net, introducing less than 1~ms of latency per frame on a parallel thread.

Only when external observations degrade or disappear does the gate update states and hand the estimate over to the safety net.

This dynamic design addresses the three costs identified above one by one. First, the extra computation never slows the main pipeline: it runs in its own thread on past states, so the front end does not wait for it. Second, the handoff adds no blocking latency: the front end only picks among predictions that are already available. Third, the prior is always in the fusion, but with a small weight when motion is healthy and a large weight when it is not, so its harm in good conditions is small, while its help stays available when conditions turn bad. In short, robustness is no longer a fixed tax paid at every step: the system spends a little while things are healthy, and more only when something goes wrong.

To address the second and third challenges, surviving without perception and generalization, we introduce a learned rigid-body motion prior behind the gate. A single design choice addresses both challenges: a motion-only prior that models only the kinematic regularities shared by all rigid-body platforms. 

On the one hand, because the prior depends on no external observation, it keeps estimating motion when cameras, LiDARs, and even IMU all fail—fulfilling the role of internal sensing. 
On the other hand, since the rigid-body motion prior is learned from historical trajectories, it can plug into pipelines with different modalities even without retraining, and transfers directly across aerial, legged, and wheeled platforms. 
One prior, therefore, serves both as the recovery mechanism that survives total perception loss and as the modality-agnostic core that works wherever it is deployed. 
In summary, we present MotionShield, a safety-net framework designed for zero-cost and generalizable odometry under sensor degradation and total perception loss.

The main contributions are as follows.
\subsubsection*{Fusion with confidence}
We design a confidence-based fusion mechanism between the learned prior and odometry system.
A confidence gate decides how the two parts work together in three situations. When the front-end is completely degraded, the learned prior takes over the estimation. When the prediction of the learned prior is unreliable, the prior is rejected and the estimate comes entirely from the front-end. 
When both are healthy, the gate stays inactive: 
The estimate is still driven by the front end, as in the original pipeline: the safety net runs in its own thread, so the front end never waits on it.
Its prior always enters the fusion, but carries a small weight under nominal conditions and a large one only when the motion turns unhealthy. In this way, the safety net's influence grows only when it is really needed, and stays out of the way otherwise.

\subsubsection*{Learned rigid-body motion prior}
We introduce a learned rigid-body motion prior, which is realized by a controlled differential equation (CDE) network building on the SO(3) manifold. Then the network learns the physical motion patterns of rigid bodies from healthy trajectories. Given the available motion information, it predicts the subsequent poses and also outputs a confidence value, which is exactly the reliability measure used by the confidence gate. 
Since the prior only describes rigid-body kinematics and does not depend on any specific sensor, it is completely decoupled from the sensing modality and can be plugged into any odometry algorithm, such as visual-inertial or LiDAR-inertial, on different platforms.

\subsubsection*{Plug-and-Play Framework}
We build an asynchronous parallel framework, in which the learned prior is attached externally to any localization algorithm without changing its structure. The prior runs as an independent thread next to the front-end: it uses the most recent reliable states to predict subsequent poses in advance. When a new estimate from the front-end arrives, a prediction is already there, so the fusion can be done almost immediately and adds very little latency. This design also makes the takeover smooth when the front-end fails: the parallel thread keeps running on its own, so the predictions are continuously available even during an outage.

\subsubsection*{Extensive evaluation}
We evaluate MotionShield-the safety net built on the learned prior-across odometry algorithms of different modalities, including LiDAR-inertial and visual-inertial pipelines, and across datasets covering aerial \cite{burri2016euroc}, legged \cite{zhao2024subtmrs}, wheeled \cite{zhang2025m3dgr, zhao2024subtmrs}, and handheld platforms \cite{delmerico2018benchmark, delmerico2019uzhfpv} in both indoor and outdoor scenarios. The evaluation is complemented by field tests on handheld devices, unmanned ground vehicles, and passenger cars under real-world conditions. In all experiments, MotionShield improves the robustness and accuracy of the underlying odometry algorithms under sensor degradation and total perception loss, while introducing nearly no negative transfer in nominal conditions—confirming that the safety net is modality-agnostic, platform-transferable, and harmless when it is not needed.

\subsection*{RESULTS}
Sensor failures are common in real-world deployments: images can be blurred \cite{li2025illum}, LiDAR returns can be corrupted \cite{lee2025genzicp}, and in the worst case all external sensors, including the IMU, become unavailable \cite{zhang2025m3dgr, zhao2024subtmrs}. Existing odometry methods, however, usually cannot handle such failures \cite{zhang2024lviofusion, zheng2025fastlivo2}.
To fundamentally improve the robustness of odometry, we propose MotionShield. It improves the robustness and accuracy of the underlying algorithms and offers three advantages: the fusion adds almost no extra cost in computation, latency, or accuracy; the prior keeps the estimate alive when all perception fails; and the module is plug-and-play for odometry methods with different modalities and platforms. We evaluate MotionShield along these three advantages.

We categorize sensor degradation into three levels: partial degradation, intermittent dropout, and complete perception loss.

\subsubsection*{Theoretically grounded prevention of negative transfer}
\begin{figure}
    \centering
    \includegraphics[width=0.99\linewidth]{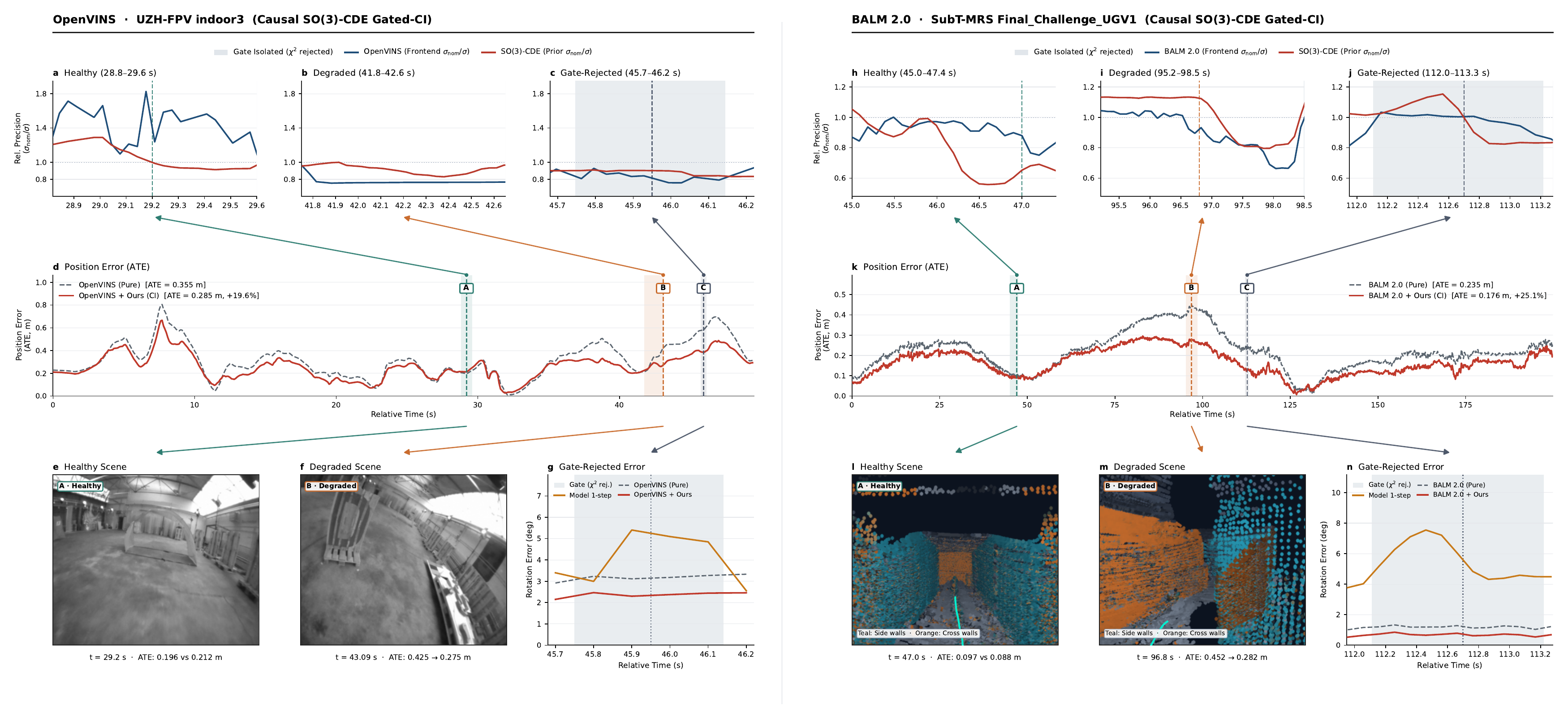}
    \caption{\textbf{Confidence-driven gating adapts to scene degradation across two front ends.}
(\textbf{a}--\textbf{c}, \textbf{h}--\textbf{j}) Relative prediction precision of the front end and of the SO(3) CDE prior over time, shown for a healthy interval, a degraded interval, and an interval in which the $\chi^2$ gate rejects the front end (shaded).
In both systems, front-end precision collapses under degradation while prior precision stays stable, so the gate progressively shifts the fusion weight toward the prior.
(\textbf{d}, \textbf{k}) Position error over the full run: the fused trajectory (red) tracks the raw front end (dashed) in healthy spans and stays bounded when the front end drifts, reducing ATE from 0.355 to 0.285~m ($+19.6\%$) for OpenVINS and from 0.235 to 0.176~m ($+25.1\%$) for BALM2.0.
(\textbf{e}, \textbf{f}, \textbf{l}, \textbf{m}) Camera images and LiDAR point clouds of the marked healthy and degraded scenes; at the marked instants, the fused error drops from 0.425 to 0.275~m (OpenVINS, degraded) and from 0.452 to 0.282~m (BALM2.0, degraded), versus 0.196 and 0.212~m and 0.097 and 0.089~m in the healthy scenes.
(\textbf{g}, \textbf{n}) During gate-rejected intervals, the fused estimate stays within roughly $3^\circ$ of ground truth, whereas one-step kinematic extrapolation accumulates up to $7.7^\circ$ of rotation error.}
\label{fig:confidence}

\end{figure}

 Since the fusion is always on, the network prior must not hurt a healthy front-end \cite{zhang2023negtransfer}.
 MotionShield achieves this with dynamic weighting instead of a hard gate \cite{zhang2016degeneracy, tuna2024xicp}. A gating function turns the two confidences of both the odometry front-end and prior prediction into a fusion weight that continuously rebalances the two trajectories---the more confident estimate counts for more, and the balance shifts as the confidences change over time (shown in Figure \ref{fig:confidence}) \cite{song2023irvio, lai2025a2do, lee2025genzicp, zheng2026residualreweight}. This suppresses negative transfer by design, and the nominal-condition results confirm this behavior. On M3DGR, where the gate runs with its default (most conservative) parameters, the ATE of the four LiDAR-inertial and LiDAR-visual-inertial front-ends changes by at most 0.81\%, while their rotation RMSE improves consistently by 2.40\%--2.88\% (Table~\ref{tab:plugplay}).
  The same pattern holds for OpenVINS on UZH-FPV, where ATE improves by 6.37\%, and rotation RMSE degrades by $2.04\%$. Across all fifteen completed front-end--dataset configurations, MotionShield yields positive ATE gains, ranging from 0.12\% (FAST-LIO2, LIO-SAM, and FAST-LIVO2 on M3DGR) to 23.78\% (BALM2.0 on ANYmal) (Table~\ref{tab:plugplay}).

\begin{table}[!t]
  \centering
  \caption{\textbf{Plug-and-play accuracy of MotionShield across heterogeneous front-ends and datasets.} Each row is a dataset-level mean over the valid sequences (valid/total in the Seqs column). +MotionShield denotes the host front-end fused with MotionShield; positive $\Delta$ [\%] denotes improvement.}
  \label{tab:plugplay}
  \footnotesize
  \begin{threeparttable}
    \small
    \setlength{\tabcolsep}{2pt}
    \renewcommand{\arraystretch}{1.1}
 
    \resizebox{0.9\textwidth}{!}{%
    % \centering
    \begin{tabular}{ll>{\centering\arraybackslash}p{3.9cm}ccccccccc}
 
      \toprule
      Front-end & Mod. &
      \makecell[l]{Platform / dataset\\(environment)} & Seqs &
      \multicolumn{3}{c}{\makecell{ATE\\{[}m{]}}} &
      \multicolumn{3}{c}{\makecell{Rot. RMSE\\{[}deg{]}}} \\
      \cmidrule(lr){5-7}\cmidrule(lr){8-10}
      & & & & Base & +MS & $\Delta$\,\% & Base & +MS & $\Delta$\,\% \\
      \midrule
      OpenVINS & VI & EuRoC (MAV, indoor) & 4/4 & 0.2340 & 0.2087 & 10.81 & 1.3159 & 1.1335 & 13.86 \\
      OpenVINS & VI & UZH-FPV  & 8/8 & 0.3750 & 0.3511 & 6.37 & 1.2996 & 1.3261 & $-2.04$ \\
      SqrtVINS & VI & EuRoC (MAV, indoor) & 4/4 & 0.1627 & 0.1620 & 0.43 & 0.8592 & 0.8581 & 0.13 \\
      SqrtVINS & VI & UZH-FPV  & 8/8 & 0.3627 & 0.3522 & 2.88 & 1.2578 & 1.1348 & 9.78 \\
      ORB-SLAM2 & V & EuRoC (MAV, indoor) & 4/4 & 0.0661 & 0.0527 & 20.27 & 0.8475 & 0.7816 & 7.78 \\
      ORB-SLAM2 & V & \makecell[tl]{UZH-FPV} & 6/8 & 2.2267 & 2.1851 & 1.87 & 17.5292 & 18.2383 & $-4.05$ \\
      FAST-LIO2 & LI & M3DGR (wheeled UGV) & 10/10 & 0.1647 & 0.1645 & 0.12 & 0.2851 & 0.2775 & 2.67 \\
      LIO-SAM & LI & M3DGR (wheeled UGV) & 10/10 & 0.1688 & 0.1686 & 0.12 & 0.2665 & 0.2601 & 2.40 \\
      Point-LIO & LI & M3DGR (wheeled UGV) & 10/10 & 0.0991 & 0.0983 & 0.81 & 0.2803 & 0.2726 & 2.75 \\
      FAST-LIVO2 & LVI & M3DGR (wheeled UGV) & 10/10 & 0.1698 & 0.1696 & 0.12 & 0.3399 & 0.3301 & 2.88 \\
      LIO-SAM & LI & \makecell[tl]{SubT-MRS (UGV)} & 6/6 & 0.0941 & 0.0916 & 2.66 & 1.1413 & 1.1067 & 3.03 \\
      Point-LIO & LI & \makecell[tl]{SubT-MRS (UGV)} & 6/6 & 0.1197 & 0.1096 & 8.44 & 0.9276 & 0.8493 & 8.44 \\
      BALM2.0 & LI & \makecell[tl]{SubT-MRS (UGV)} & 6/6 & 0.1135 & 0.1027 & 9.52 & 0.8330 & 0.8001 & 3.95 \\
      BALM2.0 & LI & ANYmal (legged) & 4/4 & 0.7982 & 0.6084 & 23.78 & 2.5303 & 2.0787 & 17.85 \\
      FAST-LIO2 & LI & \makecell[tl]{SubT-MRS (UGV)} & 6/6 & 0.1245 & 0.0966 & 22.41 & 1.0628 & 0.7986 & 24.86 \\
      AirIO & IMU-only & EuRoC (MAV, indoor) & 4/4 & 8.7786 & 8.1310 & 7.38 & 8.3332 & 2.1789 & 73.85 \\ 
      \bottomrule
    \end{tabular}
    }
     \end{threeparttable}
\end{table}

Beyond performance cost, our method has low overhead. Our MotionShield adds less than 1~ms of latency per frame by running in parallel. 
The extra computation is 3.2~MFLOPs per inference.\footnote{The 8-step SE(3) outage extrapolation uses 4.6~MFLOPs per invocation; front-end FLOPs were not instrumented, so the relative compute share is reported per module only.} The power overhead of the module is 0.03--0.10~W (mean 0.06~W), less than 1\% of the platform's total power, and the module adds 1.79~MB of parameters and at most 9.3~MB of peak RAM (see Table~\ref{tab:cost}).

%----------------------------------------------------------------------
% Table 2. Runtime overhead (cited by the negative-transfer subsection).
%----------------------------------------------------------------------

\begin{table}[!t] \centering \caption{Runtime and power cost of MotionShield (10~Hz, CPU-only). Latency is the per-frame processing time; module power and per-step energy were measured in isolation during 0.8-s outage gliding. Values are means over the sequences of each dynamics group.} \label{tab:cost} \small \setlength{\tabcolsep}{4.5pt} \renewcommand{\arraystretch}{1.15} \begin{tabular}{llcccc} \toprule Front-end & Dynamics & \makecell{Front-end\\latency [ms]} & \makecell{MotionShield\\latency [ms]} & \makecell{Module\\power [W]} & \makecell{Energy per\\step [mJ]} \\ \midrule \multirow{2}{*}
{OpenVINS} & Low & 7.51 & 7.51+0.066 & 0.06 & 5.70 \\ & High & 7.38 & 0.068 & 0.06 & 5.84 \\ \addlinespace \multirow{2}{*}
{ORB-SLAM2} & Low & 22.82 & 0.065 & 0.06 & 6.08 \\ & High & 15.15 & 0.085 & 0.05 & 4.64 \\ \addlinespace \multirow{2}{*}
{FAST-LIO2} & Low & 27.10 & 0.072 & 0.08 & 7.60 \\ & High & 26.29 & 0.077 & 0.08 & 8.14 \\ \addlinespace \multirow{2}{*}
{BALM 2.0} & Low & 4.01 & 0.066 & 0.04 & 4.03 \\ & High & 3.76 & 0.071 & 0.06 & 6.43 \\ \addlinespace \multirow{2}{*}{\makecell{AirIO\\(pure inertial)}} & Low & 5.30 & 0.069 & 0.08 & 7.65 \\ & High & 7.07 & 0.063 & 0.08 & 8.00 \\ \bottomrule \end{tabular} \par\vspace{1ex} \begin{minipage}{0.92\textwidth} 
\centering \footnotesize \raggedright 
% $^{a}$ Measured on an Intel Core i9-14900KF CPU (RAPL, 100-Hz sampling) with the C++/Eigen3 native engine; the front-end runs on four P-cores and the MotionShield sidecar on one dedicated P-core. Theoretical compute: 3.2~MFLOPs per causal 1-step inference, 4.6~MFLOPs per 8-step outage extrapolation; parameters 466{,}965 (1.79~MB); peak RAM 6.0--9.3~MB. MotionShield latency is the end-to-end online fusion latency of the latest evaluation round (per-sequence values in the summary spreadsheet); the BALM2.0 row retains the earlier sidecar-only measurement pending re-measurement.
\end{minipage}
\end{table}

\subsubsection*{Recovery under perception loss}
 With trajectory prediction, extrapolation, and the dynamic gating described above, MotionShield makes odometry algorithms robust to perception degradation. We test this at three levels of severity.

\textbf{Partial degradation.}
The front-end still outputs a trajectory, but its confidence collapses \cite{li2025illum, you2026lowlight, lee2025genzicp}. The gate shifts the fusion weight to the predicted trajectory, and accuracy recovers. We applied natural and artificial occlusions and degraded the camera's image quality on EuRoC, SubT-MRS, and M3DGR \cite{zhao2024subtmrs, zhang2025m3dgr}, and evaluated the fast indoor FPV flights of UZH-FPV and the legged ANYmal sequences under the same protocol (Table~\ref{tab:recovery}). On the visually degraded EuRoC sequences, MotionShield improves OpenVINS by 6.8\%--15.0\% ATE and ORB-SLAM2 by 24.2\%--31.7\% ATE. On UZH-FPV, the ATE gains are 9.4\%--19.6\% for OpenVINS and 10.0\%--19.6\% for ORB-SLAM2. On the degraded SubT-MRS runs, FAST-LIO2 improves by 23.7\%--41.9\% ATE and Point-LIO by 8.1\%--18.1\% ATE (both with the tuned gate configuration), and BALM2.0 improves by 25.1\% on FCU1 with closed-loop extrapolation. On the legged ANYmal sequences, BALM2.0 improves by 16.2\%--42.6\% ATE on three of the four sequences, including the largest per-sequence gain in this study (42.6\% on anymal\_4). On the M3DGR low-light and occlusion sequences, where the gate runs with its default conservative parameters, ATE changes by at most 0.19\% while rotation RMSE still improves by 2.3\%--2.8\%. Fig.~\ref{fig:confidence} shows the confidence curves over the whole run: during degradation, the predicted trajectory's confidence rises markedly while the front-end's confidence falls sharply.

\textbf{Complete exteroceptive loss.} 
When only an inertial front end is available, MotionShield still helps in this scenario: on the natively inertial-only front end (AirIO) \cite{qiu2025airio, chen2024inertialsurvey}, 
fusing the predicted trajectory reduces ATE by 7.38\% and rotation RMSE by 73.85\% relative to raw IMU integration (as reported in Table~\ref{tab:plugplay}).

\textbf{Total sensor failure.} We test on the worst case: camera, LiDAR, and IMU all failing at once. We physically cut all sensor streams for 0.1--0.8~s every 5.0~s across four front-ends (OpenVINS, ORB-SLAM2, FAST-LIO2, and BALM~2.0) and four datasets (UZH-FPV, EuRoC, M3DGR, and SubT-MRS), covering 220 sequence--outage runs. With dynamic trajectory extrapolation, the module keeps the localization output within a reasonable range for a bounded time \cite{li2003models}: on the wheeled platform, recurring 0.8-s outages raise the full-trajectory ATE of FAST-LIO2 only from 0.166~m to 0.214~m, i.e., 1.29$\times$ the healthy baseline. 

Averaged over each dataset, MotionShield reduces the outage-induced ATE of the IMU-dependent front-ends by 1.3--52.4$\times$ (Table~\ref{tab:outage}).
The gain is remarkable on the most violent handheld sequence. MotionShield keeps a usable estimate in 214 of the 220 runs, whereas the raw front-ends lose tracking or diverge in 46 of them.
This confirms the safety-net capability: when perception fails, the estimate survives.

\begin{table}
 
  \caption{Recovery under partial degradation: per-sequence results. Positive $\Delta$ [\%] denotes improvement. The gate configuration of each row follows Table~\ref{tab:plugplay} (default, conservative parameters unless stated otherwise).}
  \label{tab:recovery}
  \noindent\begin{minipage}{\textwidth}
  \centering
  \begin{threeparttable}
  \small
  \setlength{\tabcolsep}{2.0pt}
  \renewcommand{\arraystretch}{1.15}
   \resizebox{!}{8cm}{%
  \begin{tabular}{l>{\raggedright\arraybackslash}p{5cm}lcccc}
    \toprule
    Front-end & Dataset (scenario) & Sequence &
    \makecell{Baseline\\ATE [m]} &
    \makecell{+MS\\ATE [m]\tnote{a}} &
    \makecell{ATE \\$\Delta$[\%]} &
    \makecell{Rot. \\$\Delta$[\%]} \\
    \midrule
    \multirow{2}{*}[-0.4ex]{OpenVINS} & \multirow{2}{4.2cm}{EuRoC (aggressive flight, low texture)} & MH\_04\_difficult & 0.2670 & 0.2269 & 15.02 & 16.86 \\
      & & MH\_05\_difficult & 0.2604 & 0.2426 & 6.84 & 12.94 \\
    \midrule
    \multirow{2}{*}[-0.4ex]{ORB-SLAM2} & \multirow{2}{4.2cm}{EuRoC (aggressive flight, low texture)} & MH\_04\_difficult & 0.1199 & 0.0819 & 31.69 & 35.26 \\
      & & MH\_05\_difficult & 0.0652 & 0.0494 & 24.23 & $-2.26$ \\
    \midrule
    \multirow{2}{*}[-0.4ex]{OpenVINS} & UZH-FPV (fast FPV, indoor) & indoor3 & 0.3546 & 0.2851 & 19.60 & $-16.82$ \\
      & & indoor9 & 0.4278 & 0.3877 & 9.37 & 3.75 \\
    \midrule
    \multirow{2}{*}[-0.4ex]{ORB-SLAM2} & UZH-FPV (fast FPV, indoor) & indoor3 & 0.2978 & 0.2395 & 19.58 & 59.99 \\
      & & indoor6 & 1.6116 & 1.4509 & 9.97 & 27.56 \\
    \midrule
    \multirow{2}{*}[-0.4ex]{FAST-LIO2} & M3DGR (low light, default) & Dark03 & 0.1765 & 0.1766 & $-0.06$ & 2.25 \\
      & M3DGR (occlusion, default) & Occlusion01 & 0.1542 & 0.1539 & 0.19 & 2.82 \\
    \midrule
    \multirow{2}{*}[-0.4ex]{FAST-LIO2} & \multirow{2}{4.2cm}{SubT-MRS (cave, tuned config)} & LCH3\tnote{a} & 0.2918 & 0.1696 & 41.88 & 39.77 \\
      & & FCU1\tnote{a} & 0.1767 & 0.1349 & 23.66 & 24.96 \\
    \midrule
    \multirow{2}{*}[-0.4ex]{Point-LIO} & \multirow{2}{4.2cm}{SubT-MRS (cave, tuned config)} & LCH3\tnote{a} & 0.2429 & 0.1990 & 18.07 & 17.48 \\
      & & FCU1\tnote{a} & 0.1414 & 0.1299 & 8.13 & 6.13 \\
    \midrule
    BALM2.0 & SubT-MRS (closed-loop extrap) & FCU1\tnote{a} & 0.2355 & 0.1765 & 25.05 & 28.72 \\
    \midrule
    \multirow{4}{*}[-1.2ex]{BALM2.0} & \multirow{4}{4.2cm}{ANYmal (legged, tuned)} 
    & anymal\_1 & 0.3827 & 0.3790 & 0.95 & $-4.84$ \\
      & & anymal\_2 & 0.7794 & 0.6357 & 18.44 & 27.44 \\
      & & anymal\_3 & 0.8859 & 0.7425 & 16.19 & 8.85 \\
      & & anymal\_4 & 1.1449 & 0.6578 & 42.55 & 37.33 \\
    \bottomrule
  \end{tabular}
  }
  \begin{tablenotes}[flushleft]
    \footnotesize
    \item[a] MS is short for MotionShield; LCH3 denotes Laurel\_Caverns\_Handheld3; FCU1 denotes Final\_Challenge\_UGV1.
    % \item[b] The anymal\_1 sequence shows a rotation degradation under investigation (see also Table~\ref{tab:plugplay}); it is retained for completeness and included in the ANYmal dataset mean.
  \end{tablenotes}
\end{threeparttable}
  \end{minipage}
 
\end{table}

\begin{table}
  \centering
  \caption{Total sensor failure: recovery under recurring full stream outages (all sensors cut for 0.1--0.8~s every 5.0~s; 220 sequence--outage runs). FullATE is the closed-loop full-trajectory ATE over the whole run; ranges span the five outage durations. Failures count runs in which the estimate is lost (LOST) or diverges (FullATE $>100$~m).}
  \label{tab:outage}
  \begin{threeparttable}
    \small
    \setlength{\tabcolsep}{3pt}
    \renewcommand{\arraystretch}{1.15}
    \begin{tabular}{l>{\raggedright\arraybackslash}p{2.2cm}cccccc}
      \toprule
      Front-end & Dataset (runs) &
      \makecell{Healthy\\ATE [m]} &
      \makecell{Raw-outage\\ATE [m]} &
      \makecell{+MS\\ATE [m]} &
      \makecell{Improve \\ $\times$  } &
      \makecell{Failures\\(raw $\rightarrow$ fused)} \\
      \midrule
      OpenVINS & UZH-FPV (40) & 0.425 & 6.132--73.294 & 0.525--5.708 & 11.7--52.4 & 16 $\rightarrow$ 0 \\
      OpenVINS & EuRoC (20) & 0.196 & 0.243--9.045 & 0.187--56.157 & 1.3--28.7 & 12 $\rightarrow$ 3 \\
      ORB-SLAM2 & UZH-FPV (30) & 1.944 & 1.051--1.584 & 2.785--5.836 & 0.31--0.57 & 15 $\rightarrow$ 2 \\
      ORB-SLAM2 & EuRoC (20) & 0.061 & 0.067--0.178 & 1.091--2.438 & 0.03--0.18 & 0 $\rightarrow$ 0 \\
      FAST-LIO2 & SubT-MRS (30) & 0.119 & 0.285--6.502 & 0.111--16.854 & 0.56--10.8 & 3 $\rightarrow$ 0 \\
      FAST-LIO2 & M3DGR (50) & 0.166 & 0.166--0.186 & 0.166--0.214 & 0.87--1.00 & 0 $\rightarrow$ 1 \\
      BALM 2.0 & SubT-MRS (30) & 0.114 & 0.118--1.136 & 0.383--1.481 & 0.08--2.96 & 0 $\rightarrow$ 0 \\
      \midrule
      \multicolumn{6}{l}{\textit{Total: 220 runs; failures 46 $\rightarrow$ 6.}} \\
      \bottomrule
    \end{tabular}
  \end{threeparttable}
\end{table}

To verify the plug-and-play capability of MotionShield,
we integrated the same module into nine front-end algorithms spanning the various sensing-modality spectrum:
a pure IMU algorithm (AirIO) \cite{qiu2025airio}, a vision-only algorithm (ORB-SLAM2) \cite{murartal2017orbslam2}, visual-inertial algorithms (OpenVINS and UL-VIO) \cite{geneva2020openvins, park2024ulvio}, LiDAR-inertial algorithms (LIO-SAM, FAST-LIO2, Point-LIO, and BALM2.0) \cite{shan2020liosam, xu2022fastlio2, he2023pointlio, liu2023balm2}, and a LiDAR-visual-inertial algorithm (FAST-LIVO2) \cite{zheng2025fastlivo2}. The module was then evaluated on datasets from common robotic platforms, including UAVs \cite{burri2016euroc}, wheeled robots \cite{zhang2025m3dgr, zhao2024subtmrs}, wearable devices \cite{delmerico2018benchmark, delmerico2019uzhfpv}, and legged robots \cite{zhao2024subtmrs}, covering diverse indoor and outdoor environments. MotionShield achieved positive ATE gains in all fifteen completed front-end--dataset configurations, ranging from 0.12\% to 23.78\% (Table~\ref{tab:plugplay}): under degradation, the accuracy of each host algorithm improves by 1.87\%--23.78\% at the dataset level (up to 42.6\% on individual sequences), while under nominal conditions it remains unchanged (ATE within 0.12\%, i.e., with rotation RMSE still improving by 2.40\%--2.88\%). Notably, the module treats every front-end 
through the same interface and the same fusion weights:
The integration involves no retraining and no modification of the host algorithm---except the information fusion settings; no algorithm-specific tuning is needed, and the improvement is consistent whether the host senses through a camera, a LiDAR, or the IMU alone.

Beyond the benchmarks, we deployed MotionShield on wearable devices, unmanned ground vehicles, and cars, with field tests covering up to 100~km and 3~hours. These deployments involve challenging conditions in the real world, including long straight roads, sharp turns, sudden braking, and other aggressive maneuvers, as well as common disturbances such as dynamic occlusion, high-frequency jitter, low visibility, and severe illumination changes. MotionShield consistently outperformed the baselines in all field tests.

\begin{figure}
    \centering
    \includegraphics[width=0.99\linewidth]{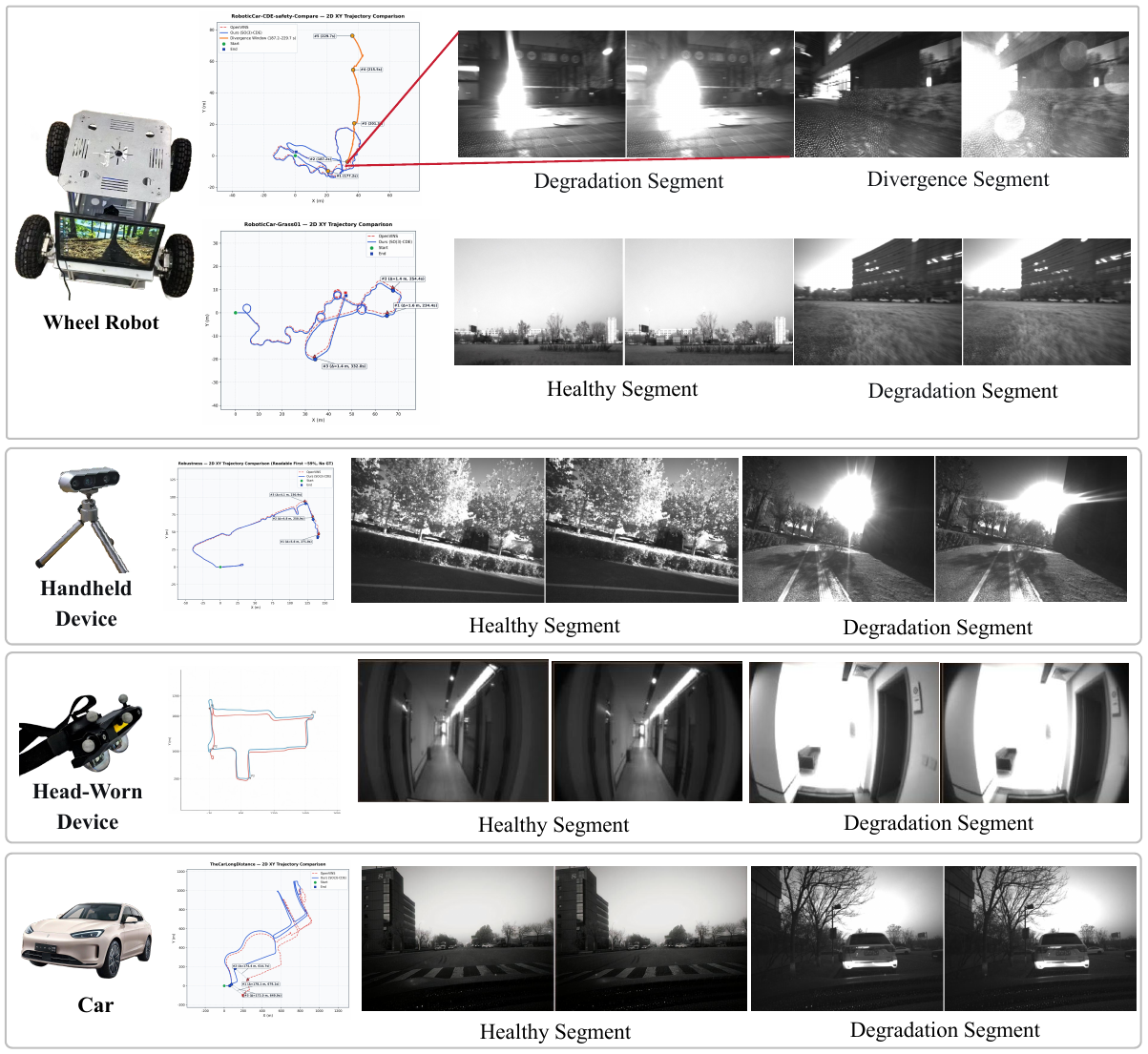}
\caption{\textbf{Deployment of MotionShield across different platforms.}
Each row shows one platform (wheeled robot, handheld device, head-worn device, and car): camera views of a healthy span and a degraded span (dynamic occlusion, motion blur, or low visibility), along with the resulting 2D trajectory compared with the raw front end. The raw front end (dashed) tracks well in healthy spans but drifts when degradation sets in; with MotionShield (red), there is a clear improvement at multiple turns. In the wheeled-robot run (top), the front end diverges entirely during the marked divergence segment, while MotionShield keeps tracking. In addition, during the wheeled robot's circular motion over multiple rounds along the same trajectory, the raw OpenVINS shows pronounced trajectory misalignment, whereas MotionShield remains consistently aligned. In the loop-closure experiments with the head-worn device and the car, MotionShield also stays closer to the origin than the raw algorithm.}

%Each row shows one platform (wheeled robot, handheld device, head-worn device, and car): camera views of a healthy span and of a degradation span (dynamic occlusion, motion blur, or low visibility), and the resulting 2D trajectory against ground truth.
%The raw front end (dashed) tracks well in healthy spans but drifts when degradation sets in; with MotionShield (red), the fused trajectory stays on the ground-truth path.
%In the wheeled-robot run (top), the front end diverges entirely during the marked divergence segment, while MotionShield keeps tracking.}
\label{fig:field}

\end{figure}

Figure~\ref{fig:field} shows representative runs on four carrier platforms: in each case the fused trajectory stays on the ground-truth path through the degradation segment, whereas the raw front end drifts; on the wheeled-robot run, the front end diverges entirely while MotionShield keeps tracking.

% \footnote{Field-test logs are being exported; quantitative comparisons will replace this statement upon verification.} These results indicate that the learned prior is decoupled from the sensing modality and the carrier: it models the kinematics of a rigid body, which is shared across all front-ends and platforms, and is therefore transferable to any of them without retraining.

\subsubsection*{Ablation study}
We ablate MotionShield in three stages: we first validate the architecture as a whole, then the physics-grounded motion prior (the source of the gain), and finally examine the confidence-driven gating and fusion.

\paragraph{\textit{Effectiveness of the overall architecture.}}
The complete pipeline, which combines the learned prior, confidence-driven gating, and trajectory fusion, improves the host odometry whenever perception is stressed while leaving it unchanged when perception is healthy. Across the fifteen completed front-end--dataset configurations, the full system yields positive ATE gains of 0.12\%--23.78\% (Table~\ref{tab:plugplay}); under recurring total sensor failure, it reduces outage-induced ATE by 1.3--52.4$\times$ and keeps a usable estimate in all but 6 of 220 runs, versus 46 losses for the raw front-ends (Table~\ref{tab:outage}). This establishes the reference performance against which each submodule is ablated below.

\paragraph{\textit{Design of the physics-grounded motion prior.}}
We first ablate the representation, replacing the manifold parameterization while keeping the CDE backbone \cite{kidger2020ncde}, training data, and budget fixed (Table~\ref{tab:abl_representation}).
Euler-angle output is not viable: extrapolated rotation RMSE rises from 8.412$^\circ$ to 76.886$^\circ$ ($+814.00\%$) on the EuRoC holdout and from 24.659$^\circ$ to 53.256$^\circ$ ($+115.97\%$) on UZH-FPV, with the 0.8-s extrapolation position error worsening by $+146.22\%$.
This breakdown is structural rather than incidental: 89.1\% of EuRoC training scenes cross the $\pm180^\circ$ wrap boundary, and the maximum pitch reaches 83.6$^\circ$, next to the gimbal-lock singularity \cite{hemingway2018gimbal, zhou2019continuity}, so Euclidean regression toward wrapped targets produces near-180$^\circ$ errors.
Unconstrained $\mathbb{R}^4$ (quaternion) output \cite{zhou2019continuity, geist2024so3} is misleadingly competitive on EuRoC ($-0.38\%$, within noise) but collapses on UZH-FPV: rotation RMSE degrades by $+240.71\%$ (84.016$^\circ$) and the 0.8-s extrapolation position error by $+48.28\%$, with the mean quaternion-norm deviation rising from 0.0060 to 0.5709.
The mechanism is the sign ambiguity of unit quaternions \cite{geist2024so3}: EuRoC is effectively single-hemisphere ($96.9\%$ of frames with $q_w > 0$), whereas UZH-FPV mixes both hemispheres almost evenly ($43.7\%$ of frames with $q_w < 0$), so the same input rotation maps to opposite output targets and mean-squared-error regression pulls the prediction toward zero.
Manifold decoding is therefore not a cosmetic choice: it is what keeps the prior valid once the platform executes aggressive flips \cite{peretroukhin2020bso3}.

We then ablate the network, comparing the CDE \cite{kidger2020ncde} against a three-layer GRU \cite{cho2014gru}, a 1D-ResNet (TLIO-style) \cite{he2016resnet, liu2020tlio}, cubic B-spline extrapolation \cite{sommer2020bspline}, and constant angular velocity (CAV) \cite{li2003models} on the same training data and held-out sequences (Table~\ref{tab:abl_architecture}).
At the 8-step ($0.8~\mathrm{s}$) horizon, the CDE reduces rotation RMSE relative to CAV by 13.68\% on EuRoC and 49.79\% on UZH-FPV, and relative to B-spline extrapolation by 89.16\% and 78.78\%, respectively, with the margin widening monotonically with horizon.
Against learned baselines, the picture is more nuanced: the CDE matches the GRU on EuRoC ($+0.98\%$) and beats it by $18.24\%$ on UZH-FPV, while the 1D-ResNet is comparable or slightly better on UZH-FPV ($-0.30\%$ at $0.8~\mathrm{s}$) and stronger at short horizons on both datasets, though at more than twice the per-window latency ($0.203$ versus $0.093$~ms).

The differentiated advantage of the CDE thus lies at long horizons and under high dynamics, exactly the regime that matters for outage recovery.
The advantage persists across platforms: a prior trained on SubT-MRS underground sequences \cite{zhao2024subtmrs} and applied zero-shot, without retraining, to the held-out ANYmal quadruped sequence (361.1~s, ground-truth history as the window input) achieves a rotation RMSE at $0.8~\mathrm{s}$ of 5.597$^\circ$, within 0.6\% of the 5.566$^\circ$ obtained by a same-architecture prior trained from scratch on ANYmal (a retention of 99.45\%), and the 0.8-s absolute position error of the Adaptive-SE3 variant retains 99.83\% (0.1819 m versus 0.1816 m), with identical periodic-outage ATE (0.0990 m) (Table~\ref{tab:abl_transfer}).
On this single-platform transfer, the network therefore behaves as a platform-agnostic rigid-body kinematics model rather than a platform-specific pattern detector.

\paragraph{\textit{Confidence-driven gating and fusion.}}
Finally, we ablate the mechanisms that decide how much the prior is trusted. Gate-parameter sensitivity is modest and monotonic in the expected direction: on SubT-MRS, the conservative default configuration improves FAST-LIO2 by 22.41\% ATE \ref{tab:plugplay}, and enabling closed-loop extrapolation raises BALM2.0 to 9.52\% at the dataset level.
Removing the smooth decay $\beta_k$ while keeping the binary $\chi^2(3)$ gate \cite{mehra1970adaptive} (hard gating on the same confidences) recovers 103.1\%--105.0\% of the soft-gating gain across all degradation conditions with unchanged 3$\sigma$ consistency (100\%) (Table~\ref{tab:abl_gating}), indicating that the gate threshold and overlap-discounted covariance intersection \cite{julier1997ci, song2023irvio, lai2025a2do}, rather than the soft weighting itself, carry the anti-collapse guarantee.
By contrast, a pure 0/1 source switch that fully replaces the front end with the prior is catastrophic: under continuous noise, the RMSE rises by $1668.49\%$ with a mean NEES of 4602.81 and complete loss of covariance consistency \cite{barshalom2001estimation}, confirming that continuous convex fusion \cite{julier1997ci}, rather than discrete source selection, is what keeps the closed loop stable.

\begin{table}[t]
  \centering
  \caption{\textbf{Representation ablation of the CDE prior.} Rotation extrapolation RMSE at the 8-step ($0.8~\mathrm{s}$) horizon and adaptive SE(3) extrapolation position error (Abs@0.8$~\mathrm{s}$) on the held-out sequences, with the backbone, training data, and budget fixed. Degradation is measured relative to the SO(3) 6D variant.}
  \label{tab:abl_representation}
  \begin{threeparttable}
    \small
    \setlength{\tabcolsep}{4pt}
    \begin{tabular}{llccccc}
      \hline
      Dataset (holdout) & Output param. &
      \makecell{Rot@0.8s\\($^\circ$)} & \makecell{Rot.\\degrad.} &
      \makecell{SE(3) Abs@0.8s\\(m)} & \makecell{ATE\\degrad.} &
      \makecell{Quat. norm\\dev.\tnote{a}} \\
      \hline
      EuRoC (MH\_05) & SO(3) 6D (Ours) & 8.412 & -- & 0.2954 & -- & -- \\
      EuRoC (MH\_05) & Euler ZYX & 76.886 & $+814.00\%$ & 0.7273 & $+146.22\%$ & -- \\
      EuRoC (MH\_05) & Unconstrained $\mathbb{R}^4$ & 8.380 & $-0.38\%$ & 0.2942 & $-0.41\%$ & 0.0060 \\
      \midrule
      UZH-FPV (indoor3) & SO(3) 6D (Ours) & 24.659 & -- & 1.3932 & -- & -- \\
      UZH-FPV (indoor3) & Euler ZYX & 53.256 & $+115.97\%$ & 1.4825 & $+6.41\%$ & -- \\
      UZH-FPV (indoor3) & Unconstrained $\mathbb{R}^4$ & 84.016 & $+240.71\%$ & 2.0659 & $+48.29\%$ & 0.5709 \\
      \hline
    \end{tabular}
  \end{threeparttable}
\end{table}

\begin{table}[t]
  \centering
  \caption{\textbf{Architecture ablation of the motion prior.} Rotation extrapolation RMSE at the 8-step ($0.8~\mathrm{s}$) horizon on the held-out sequences. All learned models (CDE, GRU, 1D-ResNet) are trained on the same data and budget; B-Spline and CAV are training-free baselines. Gains are measured relative to the CDE.}
  \label{tab:abl_architecture}
  \begin{threeparttable}
    \small
    \setlength{\tabcolsep}{4pt}
    \begin{tabular}{lcccccc}
      \hline
      Method & Parameters &
      \makecell{Latency (ms)\tnote{a}} &
      \makecell{EuRoC\\RMSE@0.8s ($^\circ$)} &
      \makecell{CDE\\gain} &
      \makecell{UZH-FPV\\RMSE@0.8s ($^\circ$)} &
      \makecell{CDE\\gain} \\
      \hline
      CDE (Ours)          & 440{,}659   & 0.093 / 0.095 & 8.412  & --       & 24.659  & -- \\
      GRU (3-layer)       & 1{,}062{,}762 & 0.351 / 0.289 & 8.495  & $+0.98\%$  & 30.159  & $+18.24\%$ \\
      1D-ResNet (TLIO-style) & 478{,}640 & 0.203 / 0.192 & 9.302  & $+9.57\%$  & 24.585  & $-0.30\%$ \\
      B-Spline (cubic)   & 0           & 0.184 / 0.168 & 77.615 & $+89.16\%$ & 116.181 & $+78.78\%$ \\
      CAV                 & 0           & 0.210 / 0.204 & 9.745  & $+13.68\%$ & 49.113  & $+49.79\%$ \\
      \hline
    \end{tabular}
    \begin{tablenotes}[flushleft]
      \footnotesize
      \item[a] Mean per-window forward inference time; EuRoC / UZH-FPV.
      % \item CDE gain $= (1 - \mathrm{RMSE}_{\mathrm{CDE}} / \mathrm{RMSE}_{\mathrm{baseline}}) \times 100\%$; positive values indicate lower error than the CDE's comparator.
    \end{tablenotes}
  \end{threeparttable}
\end{table}

\begin{table}[t] \centering \caption{\textbf{Cross-platform zero-shot transfer.} A prior trained on SubT-MRS is applied, without retraining, to the held-out ANYmal quadruped sequence (361.1~s), with ground-truth history as the window input to isolate extrapolation quality.} \label{tab:abl_transfer} \begin{threeparttable} \small \setlength{\tabcolsep}{3.5pt} \renewcommand{\arraystretch}{1.15} \begin{tabular}{>{}p{3.6cm}ccccc} \hline Method & \makecell{Rot@0.8s\\($^\circ$)} & \makecell{Rot mean\\1--8 ($^\circ$)} & \makecell{Abs@0.8s\\(m)} & \makecell{Periodic\\full ATE (m)} & \makecell{Periodic\\outage ATE (m)} \\ \hline Freeze & 7.553 & 4.954 & 0.3467 & 0.0896 & 0.2245 \\ World-CV (1~s LSQ $v_0$) & 7.046 & 4.232 & 0.1914 & 0.0428 & 0.1072 \\ SpecForce + $R_{\mathrm{cav}}$ & 7.046 & 4.232 & 0.2893 & 0.0643 & 0.1611 \\ \makecell[tl]{SpecForce + $R_{\mathrm{cde}}$\\(SubT-MRS zero-shot)} & 5.597 & 3.364 & 0.2756 & 0.0619 & 0.1551 \\ \makecell[tl]{Adaptive-SE3-CDE \\(SubT-MRS, zero-shot)$^{\ast}$} & 5.597 & 3.364 & 0.1819 & 0.0396 & 0.0990 \\ \makecell[tl]{SpecForce + $R_{\mathrm{cde}}$\\(ANYmal in-domain)} & 5.566 & 3.365 & 0.2730 & 0.0619 & 0.1549 \\ Adaptive-SE3-CDE (ANYmal in-domain) & 5.566 & 3.365 & 0.1816 & 0.0395 & 0.0990 \\ \hline \end{tabular} 
% \begin{tablenotes}[flushleft] \footnotesize 
% \item $^{\ast}$Zero-shot retention relative to in-domain training: rotation RMSE 99.45\% (97.91\% of the CAV-relative gain) and Adaptive-SE3 absolute ATE 99.83\%. % 
% \item In-domain rows use a same-architecture prior trained from scratch on three disjoint ANYmal sequences (Stage 1 validation RMSE 2.96$^\circ$; Stage 2 validation RE 1.89$^\circ$). 
% \end{tablenotes} 
\end{threeparttable}
\end{table}

\begin{table}
  \centering
  \caption{\textbf{Gating ablation over the full degradation spectrum.} Closed-loop OpenVINS fusion on EuRoC (MH\_01 and MH\_05, forward and reverse playback, mean of four runs), with identical confidence inputs, gate threshold ($\gamma = 11.3449$), and overlap discount ($\eta = 1/12$) across all strategies.}
  \label{tab:abl_gating}
  \begin{threeparttable}
    \small
    \setlength{\tabcolsep}{3.5pt}
    \renewcommand{\arraystretch}{1.15}
    \begin{tabular}{>{}p{3.4cm}cccccc}
      \hline
      Gating strategy &
      \makecell{Full-spectrum\\gain} &
      \makecell{Degraded\\mean gain} &
      \makecell{Worst window\\gain} &
      \makecell{Clean min.\\gain} &
      \makecell{3$\sigma$\\consistency} &
      \makecell{Max jump\\($^\circ$)} \\
      \hline
      Baseline (OpenVINS only) & $+0.00\%$ & $+0.00\%$ & $+0.00\%$ & $+0.00\%$ & 100.0\% & 18.449 \\
      % Soft-Gate-Fast-CI (Ours) & $+16.64\%$ & $+10.47\%$ & $-22.01\%$ & $-0.56\%$ & 100.0\% & 15.435 \\
      Soft-Gate (Ours) & $+19.83\%$ & $+12.63\%$ & $-22.96\%$ & $-0.08\%$ & 100.0\% & 15.479 \\
      % Hard-Gate-1-Fast-CI\tnote{a} & $+17.47\%$ & $+10.92\%$ & $-20.39\%$ & $-0.54\%$ & 100.0\% & 15.189 \\
      % Hard-Gate & $+20.44\%$ & $+13.03\%$ & $-22.49\%$ & $-0.09\%$ & 100.0\% & 15.357 \\
      \makecell[tl]{Hard-Gate-2\\(0/1 switch)} & $-571.59\%$ & $-345.06\%$ & $-2040.51\%$ & $-65.81\%$ & 63.6\% & 115.270 \\
      \hline
    \end{tabular}
  \end{threeparttable}
\end{table}

\subsection*{DISCUSSION}
Based on the above results, we report several key findings for the odometry community.
\subsubsection*{The efficient shield is available with a lightweight design}
Existing approaches to robust odometry typically pursue resilience by increasing system weight: they introduce elaborate fallback networks, redundancy-aware multi-branch estimators \cite{zhao2021superodometry, zhao2025super2, lai2025a2do}, or tightly coupled degradation-detection mechanisms \cite{zhang2024lviofusion, lee2025genzicp, zheng2026fuseonly}, each adding parameters, computation, and engineering complexity on top of the host algorithm. However, MotionShield departs from this pattern. Instead of hardening every component of the odometry pipeline, it learns the motion of the carrier itself \cite{qiu2025airio, chen2024inertialsurvey} and stands beside the host system as a single, lightweight shield. The evidence reported in this paper suggests that this design achieves an unusual combination: stable operation under degraded sensing, at a cost that is close to zero.

First, the entire MotionShield module amounts to 1.79~MB of parameters and contains no sensor-specific components.
This compactness is not incidental but structural: MotionShield models the kinematics of a rigid body rather than the sensing data of any particular modality. The same trained weights are therefore plugged, without retraining or modification, into various front-ends spanning pure inertial (AirIO) \cite{qiu2025airio}, vision-only (ORB-SLAM2) \cite{murartal2017orbslam2}, visual-inertial, LiDAR-inertial, and LiDAR-visual-inertial (FAST-LIVO2) \cite{zheng2025fastlivo2} sensing, and yield positive ATE gains in all fifteen completed front-end--dataset configurations, ranging from 0.12\% to 23.78\% (Table~\ref{tab:plugplay}).
 
Second, compactness does not come at the expense of performance. When the environment degrades (occlusions, image-quality collapse, point-cloud contamination), MotionShield improves its host algorithms by up to 42.6\% (Table~\ref{tab:recovery}). 
When only use IMU, it reduces the ATE and rotation RMSE of the inertial-only front end by 7.4\% and 73.9\%, respectively (Table~\ref{tab:plugplay}).

At the other extreme of the degradation spectrum, when camera, LiDAR, and IMU all fail simultaneously for 0.1--0.8~s, the module reduces the outage-induced ATE of the IMU-dependent front-ends by 0.08--52.4$\times$ and keeps a usable estimate in all but 6 of 220 runs, whereas the host algorithms alone lose tracking or diverge in 46 of them (Table~\ref{tab:outage}); on the wheeled platform, the full-trajectory ATE of FAST-LIO2 under recurring 0.8-s outages stays within 1.29$\times$ of the healthy baseline. This is a capability that, to our knowledge, none of the host algorithms possesses on its own.
 
Third, the computational overhead is equally small. MotionShield adds less than 1~ms of latency per frame for the general-purpose front-ends, which is a fraction of the processing time of each host front-end (Table~\ref{tab:cost}) \cite{wei2025botvio, lee2020latency}. The module itself draws less than 0.1~W (mean 0.06~W), leaving the power budget of the tested platforms, including wearable devices and battery-constrained UAVs (Fig.~\ref{fig:field}). MotionShield, in other words, is genuinely deployable, not merely demonstrable.
 
Taken together, these results carry a message beyond the specific design of MotionShield: learning the motion itself can yield high returns at extremely low cost.
The robustness that our front-ends gain under degradation is not bought with heavier networks or tighter coupling,
but with a 1.8~MB, $<$1~ms, 0.1~W safe net that models the carrier's kinematics and arbitrates when to trust it (Fig.~\ref{fig:confidence}).
We see this as an encouraging signal for the field: the regularities of motion are a rich, modality-independent source of information that odometry research has not fully explored.
Our results indicate that learning motion itself is an important and non-negligible direction for improving odometry robustness.

\subsubsection*{Limitations and future directions}
Currently, MotionShield compensates the odometry system only based on the prediction of the rotational component; translation is not directly predicted.
The main reason is that rotation and translation live on different manifolds \cite{geist2024so3, peretroukhin2020bso3}, and a single network struggles to fit both well simultaneously.
Using separate networks for the two components is feasible \cite{herath2020ronin, liu2020tlio, deng2022bingham}. Still, in our experiments (Table~\ref{tab:rotvel}), it did not perform better than the rotation-only design: with the same rotation stream, adding a translation prediction head raised the mean ATE by 22.43\% relative to MotionShield (and by 23.11\% relative to the base front end) on EuRoC, while leaving rotation RMSE unchanged.

\begin{table}[t]
  \centering
  \caption{\textbf{Translation-augmented variant versus the rotation-only design.} OpenVINS on EuRoC under nominal conditions. MS denotes MotionShield (rotation-only confidence intersection); MS + translation adds a separate velocity-prediction head. Negative percentages indicate worse ATE.}
  \label{tab:rotvel}
  \begin{threeparttable}
    \small
    \setlength{\tabcolsep}{4pt}
    \renewcommand{\arraystretch}{1.15}
    \begin{tabular}{lccccc}
      \hline
      Sequence &
      \makecell{Base OpenVINS\\ATE / Rot} &
      \makecell{MS\\ATE / Rot} &
      \makecell{MS + translation\\ATE / Rot} &
      \makecell{ATE\\versus base} &
      \makecell{ATE\\versus MS} \\ 
      \hline
      MH\_01\_easy &
        \makecell{0.1779~m /\\1.7337$^\circ$} &
        \makecell{0.1747~m /\\1.6806$^\circ$} &
        \makecell{0.2150~m /\\1.6806$^\circ$} &
        $-24.07\%$ & $-23.04\%$ \\
      MH\_04\_difficult &
        \makecell{0.2670~m /\\0.7369$^\circ$} &
        \makecell{0.2657~m /\\0.7552$^\circ$} &
        \makecell{0.3242~m /\\0.7552$^\circ$} &
        $-22.53\%$ & $-22.02\%$ \\
      Mean &
        \makecell{0.2190~m /\\1.2353$^\circ$} &
        \makecell{0.2202~m /\\1.2179$^\circ$} &
        \makecell{0.2696~m /\\1.2179$^\circ$} &
        $-23.11\%$ & $-22.43\%$ \\
      \hline
    \end{tabular}
    \begin{tablenotes}[flushleft]
      \footnotesize
      \item ATE versus base and ATE versus MS are measured for the translation-augmented variant; rotation RMSE is identical between the two MS variants because both share the same rotation stream. Obtained with the ablation pipeline
    \end{tablenotes}
  \end{threeparttable}
\end{table}

A reasonable explanation is that the two outputs were not coupled deeply enough, so that the combined model delivered less than the sum of its parts. This observation points directly to our direction of future work: coupling the prediction of rotation and translation in a more efficient way. A well-designed coupling should allow the translational part of the prior to reinforce the rotational part, and vice versa, so that the combined prediction exceeds what either component achieves alone, while keeping the computational overhead of the module at its current low level. 
We expect that such a design will also lengthen the effective extrapolation window in the total-failure case. 
Beyond this extension, we see further value in broadening the coverage of motion patterns in the training data, so that the prior remains reliable under aggressive maneuvers that are rare in the current training distribution.

\subsection*{MATERIALS AND METHODS}

\subsubsection*{System overview}
MotionShield is a plug-and-play module that attaches to the output of an arbitrary odometry front end. It takes a short history of front-end orientation estimates and their covariances, and a neural motion prior trained on rigid-body kinematics predicts how the rotation will evolve over the next frames. A confidence-driven gate then fuses the prediction with the front-end estimate, weighting each source by its reliability. Under nominal conditions, the gate leans toward the healthy front end, keeping negative transfer low and bounded; under perception degradation or complete sensor loss, the learned prior extrapolates rigid-body motion and preserves a bounded pose estimate.

\begin{figure}
    \centering
    \includegraphics[width=0.99\linewidth]{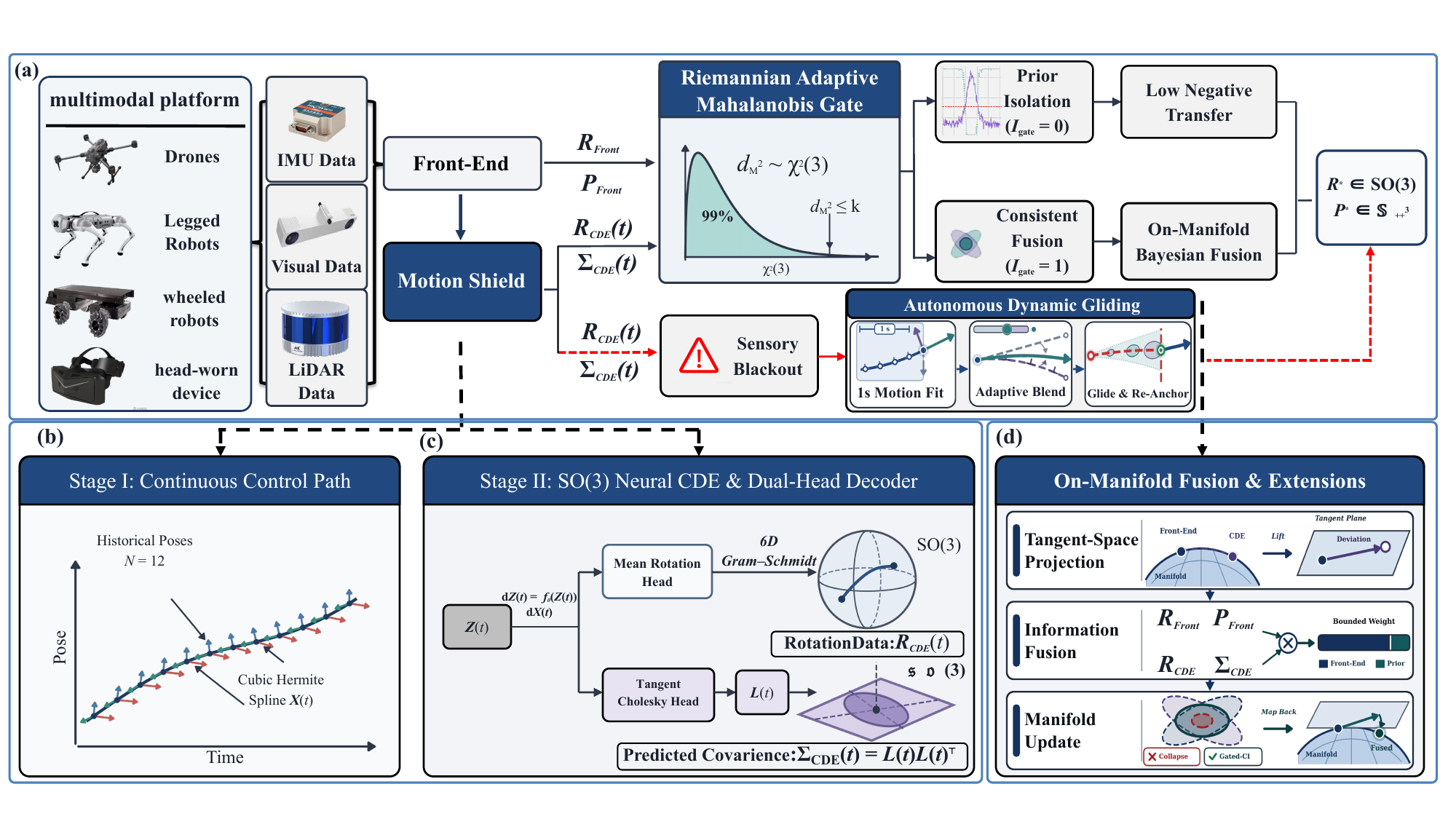}
   \caption{\textbf{Overview of the MotionShield framework.}
(\textbf{a}) The same module sits between the sensing front end and the downstream consumer on any carrier platform (drones, legged robots, wheeled robots, head-worn devices) regardless of the sensing modality (IMU, vision, LiDAR).
A \textbf{Riemannian adaptive Mahalanobis gate} compares the front-end state with the prior prediction under the predicted covariance; the normalized distance $d_{\chi^2}\!\sim\!\chi^2(3)$ is tested at the 99\% level.
When the front end is consistent ($d_{\chi^2}\!\leq\!k$), the prior is fused on the manifold; when it is not, the prior term is isolated ($L_{\mathrm{pre}}\!=\!0$), which suppresses negative transfer by construction.
A complete sensory blackout triggers \textbf{autonomous dynamic gliding}, where the module fits recent motion and seamlessly fuses the front-end estimation when measurements return.
The module outputs a rotation $R\!\in\!SO(3)$ with covariance $P\!\in\!\mathbb{S}^2_{\geq 0}$ together with the fused state and covariance.
(\textbf{b}) Stage I, continuous control path: historical poses ($N\!=\!12$) are interpolated with a cubic Hermite spline to give a continuous control signal.
(\textbf{c}) Stage II, $SO(3)$ neural CDE with a dual-head decoder: the mean rotation head is orthonormalized by Gram-Schmidt to $SO(3)$, the translation head predicts $\xi(t)$ on $\mathbb{R}^3$, and the predicted covariance factors as $\Sigma_{\mathrm{cde}}(t)\!=\!L(\theta)L(\theta)^{\mathsf T}$.
(\textbf{d}) On-manifold fusion and extensions: tangent-space projection, information-form fusion, and manifold updates, together with the outage extensions.}
\label{fig:overview}

\end{figure}

\medskip
\noindent\textbf{Problem formulation.}
We formulate odometry stabilization as causal Bayesian estimation on the rotation group $SO(3)$. At time $t_k$, the front end, whether visual, inertial, visual-inertial, or LiDAR-inertial, is treated as a black box that outputs an orientation $\mathbf{R}_{\mathrm{odo}}(t_k) \in SO(3)$ and a tangent-space covariance $\mathbf{P}_{\mathrm{odo}}(t_k) \in \mathbb{S}_{++}^3$. Estimation error is measured against the ground truth $\mathbf{R}_{\mathrm{gt}}(t_k)$ by the geodesic distance $d_{\mathrm{geo}} = \|\mathrm{Log}(\mathbf{R}_{\mathrm{gt}}^\top \hat{\mathbf{R}})\|_2$, where $\hat{\mathbf{R}}$ is whichever estimate is under evaluation.

In deployment, the odometry system is either \textit{healthy}, \textit{degraded}, or \textit{blind}, and it switches among these conditions as the environment and platform change:
\begin{itemize}
    \item \textit{Nominal tracking:} geometric and inertial constraints are well-conditioned, so $\mathbf{P}_{\mathrm{odo}}(t_k)$ stays small and well-calibrated.
    \item \textit{Sensory degradation:} motion blur, illumination shifts, dynamic clutter, wheel slip, or geometric degeneracy inflate $\mathbf{P}_{\mathrm{odo}}(t_k)$, introduce outlier residuals, or weaken rotational observability.
    \item \textit{Sensory blackouts:} exteroceptive updates disappear for an interval $\Delta t_{\mathrm{out}} > 0$, i.e., $\mathbf{P}_{\mathrm{odo}}^{-1}(t_k) \to \mathbf{0}$.
\end{itemize}

To keep producing estimates in all three conditions, MotionShield learns a rotation predictor $\mathcal{F}_\theta$. The predictor takes the $L$ most recent fused orientations, sampled every $s$ frames (i.e., a window $\mathcal{W}_{k-1}$ with overlap $1 - s/L$), and outputs a one-step-ahead prediction of the rotation at $t_k$ together with its covariance:
$(\mathbf{R}_{\mathrm{cde}}(t_k \mid t_{\le k-1}), \boldsymbol{\Sigma}_{\mathrm{cde}}(t_k))$. One subtlety matters here. The input window consists of past \emph{fused} estimates, which already contain the predictor's own past output, so the prediction error and the front-end error are correlated through an unknown cross-covariance $\mathbf{C}_k \neq \mathbf{0}$. A standard fusion scheme treats the two errors as independent and therefore becomes overconfident when fusion runs at a high rate. Our fusion rule based on dynamic confidence gating remains consistent under this correlation.

\medskip
\noindent\textbf{Design requirements.}
Given the odometry system estimation $(\mathbf{R}_{\mathrm{odo}}, \mathbf{P}_{\mathrm{odo}})$ and
the prior prediction $(\mathbf{R}_{\mathrm{cde}}, \boldsymbol{\Sigma}_{\mathrm{cde}})$,
we seek a fusion operator that produces a fused estimate
$(\mathbf{R}^*(t_k), \mathbf{P}^*(t_k))$ with three properties:

\begin{enumerate}
    \item \textit{When the front end is healthy.}
    Under nominal tracking, fusion should not make the estimate worse:
    $\mathbb{E}[d_{\mathrm{geo}}(\mathbf{R}^*, \mathbf{R}_{\mathrm{gt}})] \le
    \mathbb{E}[d_{\mathrm{geo}}(\mathbf{R}_{\mathrm{odo}}, \mathbf{R}_{\mathrm{gt}})] + \epsilon_{\mathrm{tol}}$.
    In the limit of a highly confident front end, the output should reduce to the
    front end itself, $\mathbf{R}^* = \mathbf{R}_{\mathrm{odo}}$.

    \item \textit{When the front end fails.}
    Under degradation or blackouts, the operator should exploit the continuity of
    system dynamics to drift less than both the standalone front end and simple
    kinematic extrapolation. When an outage lasts longer than the prediction horizon,
    the covariance should grow smoothly with the accumulated error rather than diverge.

    \item \textit{Stay consistent in closed loop, and stay causal.}
   Because the front-end and prior errors are correlated through the cross-covariance
$\mathbf{C}_k$, the fused covariance must remain conservative: the normalized estimation error squared (NEES) should stay close to its expected value, the dimension of the estimation problem. The prior must depend only on states up to $t_{k-1}$, and it must add no blocking latency to the tracking thread.
\end{enumerate}

\subsubsection*{Neural CDE motion prior}
 \noindent\textbf{Control path construction from recent motion.}
In real deployments, the front-end output is noisy in practice: the platform vibrates, measurements do not arrive at evenly spaced times, and sometimes the
sensors drop out for an interval $\Delta t_{\mathrm{out}} > 0$.
Existing predictors handle these disturbances poorly. Kinematic models rely on finite differences, so noise in the input is amplified; recurrent networks predict
one step at a time, and the small errors build up over time.

We therefore describe the recent motion as a smooth curve in time, built from the
most recent $L$ fused orientations $\mathcal{W}_{k-1} = \{\mathbf{R}^*(t_{k-L}), \dots, \mathbf{R}^*(t_{k-1})\}$.
Concretely, we append the timestamp $t_i$ to the vectorized rotation $\mathrm{vec}(\mathbf{R}^*(t_i))$ of each frame, forming $\mathbf{p}_i = [\mathrm{vec}(\mathbf{R}^*(t_i))^\top, \, t_i]^\top$, and connect these points with piecewise cubic Hermite splines. The spline defines a curve $\mathbf{X}(t)$ that passes through every observed orientation and is smooth in the
sense of having a continuous first derivative $\mathrm{d}\mathbf{X}(t)/\mathrm{d}t$
(equivalently, it is $C^1$). Two properties follow. First, the timestamps are part of the curve's construction, so unevenly sampled frames require no extra handling. Second, since the curve depends only on past orientations, it can be extrapolated beyond the last observation to bridge sensor outages.

With the input representation $\mathbf{X}(t)$ in place, we now describe the prior $\mathcal{F}_\theta$: a continuous-time temporal core (latent dynamics evolution), an output stage that decodes an orientation and a calibrated covariance (dual-head manifold decoding), and a training and deployment scheme that keeps the prior modality-agnostic (decoupled training and modality-agnostic deployment).

\medskip
\noindent\textbf{Latent dynamics via a neural controlled differential equation.}
Given the motion record $\mathbf{X}(t)$, the prior predicts future orientations from it. We encode the motion history in a continuous latent state $\mathbf{Z}(t)$ that evolves with the observed path, using a Neural Controlled Differential Equation (CDE):

\begin{equation}
    \mathrm{d}\mathbf{Z}(t) = f_\theta(\mathbf{Z}(t))\,\mathrm{d}\mathbf{X}(t),
    \qquad \mathbf{Z}(t_{k-L}) = \phi_{\theta_{\mathrm{init}}}(\mathbf{X}(t_{k-L})).
\end{equation}

It is obvious that the latent state changes only when the observed orientation changes: when the robot holds still, $\mathbf{X}(t)$ is constant and $\mathbf{Z}(t)$ stays unchanged; when it turns quickly, $\mathbf{Z}(t)$ changes quickly; and the network $f_\theta$ sets how strongly each motion direction pushes the state. This is the key difference from an RNN. An RNN state exists only at frame times, whereas $\mathbf{Z}(t)$ is defined at every instant, so the elapsed time between frames is accounted for by the integration itself rather than by any special handling of timestamps. In practice, the equation is integrated from $t_{k-L}$ directly to the
query time $t_k$ in a single pass, without stepping through the intermediate frames.

\medskip
\noindent\textbf{Dual-head decoding on the rotation manifold.}
The latent state $\mathbf{Z}(t)$ is an abstract vector that the fusion stage cannot use directly; the output stage must turn it into an orientation and a statement of
how much to trust that orientation. Two parallel heads read the same $\mathbf{Z}(t)$ and produce these two quantities.

The orientation head first maps $\mathbf{Z}(t)$ to a six-dimensional vector and then projects it onto $SO(3)$ by Gram-Schmidt orthonormalization
$\psi_{\mathrm{GS}}: \mathbb{R}^6 \to SO(3)$ \cite{zhou2019continuity}:
\begin{equation}
    \mathbf{R}_{\mathrm{cde}}(t) = \psi_{\mathrm{GS}}\!\left(g_\mu(\mathbf{Z}(t))\right) \in SO(3).
\end{equation}

The covariance head outputs a lower-triangular Cholesky factor $\mathbf{L}(t) \in \mathbb{R}^{3 \times 3}$ with strictly positive diagonal entries and unconstrained off-diagonal entries, which defines a symmetric positive-definite covariance in the tangent space $\mathfrak{so}(3)$:
\begin{equation}
    \boldsymbol{\Sigma}_{\mathrm{cde}}(t) = \mathbf{L}(t)\mathbf{L}(t)^\top \in \mathbb{S}_{++}^3.
\end{equation}

This is the same trick as above: the Cholesky form is positive definite by construction, so the covariance is always invertible for the downstream gating and fusion. Keeping the full matrix, rather than a diagonal or fixed noise model, lets the off-diagonal terms express cross-axis error correlations during rapid turns. Finally, the covariance is expected to grow smoothly with motion intensity and prediction horizon.

\medskip
\noindent\textbf{Decoupled training for modality-agnostic deployment.}
The prior is trained on plain rigid-body $SO(3)$ trajectories only. No sensor data and no degraded scenes are needed: what the network has to learn is how a rigid body moves, not how a particular sensor fails. Training proceeds in two simple steps. In the first step, the latent dynamics and the orientation head learn to reproduce past motion and to predict future orientations, i.e., to make the prediction itself accurate. In the second step, the orientation branch is frozen, and only the covariance head is trained, so that the second step cannot spoil what the first step achieved. The training signal is the Riemannian negative log-likelihood of the tangent error $\mathbf{e}_{\mathrm{cde}}(t) = \mathrm{Log}(\mathbf{R}_{\mathrm{gt}}(t)^\top \mathbf{R}_{\mathrm{cde}}(t))$:

\begin{equation}
    \mathcal{L}_{\mathrm{NLL}}(t) = \frac{1}{2}\left\|\mathbf{L}(t)^{-1}\mathbf{e}_{\mathrm{cde}}(t)\right\|_2^2
    + \sum_{i=1}^{3} \ln L_{ii}(t) + \frac{3}{2}\ln(2\pi).
\end{equation}

In plain terms, the loss makes the predicted uncertainty match the actual errors: variance must grow where the prediction often misses, and the logarithmic term shrinks it where it is inflated without cause. The loss is smallest when the predicted error ranges are just wide enough to contain the mistakes the prior actually makes.

Deployment is where this design pays off. Everything the prior consumes is a stream of measured orientations, and nothing else: no images, no point clouds, no raw IMU readings. This is why the same trained network works on a different sensor setup or a different robot without any retraining. The only adaptation it needs is a one-time calibration step that rotates the predicted orientation, together with $\boldsymbol{\Sigma}_{\mathrm{cde}}(t)$, into the body frame used by the front end.

Online, the prior works in parallel with the front end, always on measurements from before the current frame ($t \le t_{k-1}$). Two consequences follow. The front end is never slowed down, since it does not have to wait for the before finish. And the prior never has access to future information, so its prediction $(\mathbf{R}_{\mathrm{cde}}(t_k \mid t_{\le k-1}), \, \boldsymbol{\Sigma}_{\mathrm{cde}}(t_k))$ is causal by construction. This prediction is handed to the dynamic gating module, which weighs it against the front-end estimate to decide how much to trust each.

\subsubsection*{Dynamic confidence gating} 
\label{sec:fusion}

\noindent\textbf{Consistency gating via the Mahalanobis distance.}
Before trusting the learned prior, we first check whether it agrees with the front end. The disagreement between the two estimates is a small relative rotation, expressed as a rotation vector, $\mathbf{e}_{\mathrm{rel}}(t_k) = \mathrm{Log}\!\left(\mathbf{R}_{\mathrm{cde}}(t_k)^\top \mathbf{R}_{\mathrm{odo}}(t_k)\right)$.

To judge whether this disagreement is acceptable, we compare it against the combined uncertainty of the two estimates, $\boldsymbol{\Sigma}_{\mathrm{innov}}(t_k) = \mathbf{P}_{\mathrm{odo}}(t_k) + \boldsymbol{\Sigma}_{\mathrm{cde}}(t_k)$, where $\boldsymbol{\Sigma}_{\mathrm{cde}}(t_k)$ adds an angular-rate safety margin to the Neural CDE covariance for unseen rapid motion.
The verdict is a squared Mahalanobis distance, i.e., how many standard deviations the disagreement spans, plus a smooth gating factor:
\begin{equation}
d_M^2(t_k) = \mathbf{e}_{\mathrm{rel}}(t_k)^\top \boldsymbol{\Sigma}_{\mathrm{innov}}(t_k)^{-1} \mathbf{e}_{\mathrm{rel}}(t_k), \qquad \beta_k = \exp\!\left(-\frac{d_M^2(t_k)}{2\sigma_g^2}\right).
\end{equation}

Because the disagreement lives in $\mathfrak{so}(3)$, $d_M^2(t_k)$ behaves like a $\chi^2(3)$ variable when both estimates report honest uncertainties, and the $\chi^2(3)$ threshold therefore marks the line beyond which the disagreement is no longer plausible. A prior that crosses this line is rejected outright, and the pose stays with the front end, $\mathbf{R}^*(t_k) = \mathbf{R}_{\mathrm{odo}}(t_k)$. Passing this check does not earn the prior full trust: the smooth factor $\beta_k \in (0, 1]$ shrinks its weight as the disagreement grows; therefore, the pose never jumps even when the prior begins to drift.

\noindent\textbf{Confidence-weighted fusion with an overlap discount}
The front end and the prior are not independent sources: both read the same recent history, and their time windows overlap by $1 - s/L$.
Treating them as independent would count the same evidence twice and shrink the fused covariance unrealistically, a failure known as covariance collapse.
Therefore, the part of the prior that repeats the front end should not be counted again. To avoid this, we apply an overlap discount: the more the two windows overlap, the less weight the prior receives.

Concretely, we down-weight the prior by the non-overlapping window fraction $\eta = s/L$ and fold every gating factor into a Covariance Intersection update, a fusion rule that stays safe no matter how correlated the two errors are:
\begin{equation}
\omega_{\mathrm{eff}}(t_k) = 1 - \eta\,\mathcal{I}_{\mathrm{gate}}(t_k)\,\beta_k\,(1 - \omega_{\mathrm{ci}}), \qquad \eta = \frac{s}{L},
\end{equation}
where $\omega_{\mathrm{ci}} \in (0, 1)$ is chosen on the fly from the relative covariances of the two sides.
The fused covariance and orientation then follow in closed form on $SO(3)$:
\begin{equation}
\mathbf{P}^*(t_k)^{-1} = \omega_{\mathrm{eff}}\,\mathbf{P}_{\mathrm{odo}}(t_k)^{-1} + (1 - \omega_{\mathrm{eff}})\,\boldsymbol{\Sigma}_{\mathrm{cde}}(t_k)^{-1},
\qquad
\mathbf{R}^*(t_k) = \mathbf{R}_{\mathrm{odo}}(t_k)\,\mathrm{Exp}\!\left(-\mathbf{K}_{\mathrm{ci}}(t_k)\,\mathbf{e}_{\mathrm{rel}}(t_k)\right),
\end{equation}
with gain $\mathbf{K}_{\mathrm{ci}}(t_k) = (1 - \omega_{\mathrm{eff}})\,\mathbf{P}^*(t_k)\,\boldsymbol{\Sigma}_{\mathrm{cde}}(t_k)^{-1}$.
Regardless of how the two errors correlate, this rule never reports a covariance tighter than the actual error, so the stated confidence stays honest: measured against its own covariance, the actual error stays at the level a 3-DoF pose should have (NEES $\approx 3$).
The weighting also does the right thing in the two extreme cases.
When the front end is healthy ($\mathbf{P}_{\mathrm{odo}} \ll \boldsymbol{\Sigma}_{\mathrm{cde}}$), $\omega_{\mathrm{eff}}$ approaches one, and the prior, however poor, cannot spoil an already accurate estimate.
When sensors degrade, $\mathbf{P}_{\mathrm{odo}}$ grows quickly, and the weight shifts smoothly toward the learned prior, without a jump at the handover.

\noindent\textbf{Gliding on the prior when all sensors fail.}
When all sensors drop out ($\mathbf{P}_{\mathrm{odo}}^{-1}(t_k) \to \mathbf{0}$), the front end has nothing left to say, and the estimate hands over smoothly to the prior.
For elapsed outage time $\tau \in (0, \tau_{\max}]$, the orientation and its covariance come directly from the Neural CDE as $\mathbf{R}^*(t_{\mathrm{last}} + \tau) = \mathbf{R}_{\mathrm{cde}}(t_{\mathrm{last}} + \tau)$ and $\mathbf{P}^*(t_{\mathrm{last}} + \tau) = \boldsymbol{\Sigma}_{\mathrm{cde}}(t_{\mathrm{last}} + \tau)$.

Without any sensors, even an IMU, we go back to the healthy motion just before the outage: over that period, rigid-body translation depends linearly on three constant quantities, the anchor position $\mathbf{p}_0$, the velocity $\mathbf{v}_0$, and the body-frame specific force $\mathbf{f}_b$:
\begin{equation}
\mathbf{p}(t_{\mathrm{last}} + t_{\mathrm{rel}}) - \frac{1}{2}\mathbf{g}\,t_{\mathrm{rel}}^2 = \mathbf{p}_0 + t_{\mathrm{rel}}\,\mathbf{v}_0 + \left(\int_{0}^{t_{\mathrm{rel}}}\!\int_{0}^{u} \mathbf{R}^*(t_{\mathrm{last}} + s)\,\mathrm{d}s\,\mathrm{d}u\right)\mathbf{f}_b,
\end{equation}
where $\mathbf{g}$ denotes the gravity vector.
A weighted regularized least-squares fit on the past poses alone yields $(\mathbf{p}_0, \mathbf{v}_0, \mathbf{f}_b)$.
Once these are known, the rotation predicted by the Neural CDE drives the translation forward during the outage:
\begin{equation}
\mathbf{p}_{\mathrm{sf}}(\tau) = \mathbf{p}_0 + \tau\,\mathbf{v}_0 + \int_{0}^{\tau}\!\int_{0}^{u}\!\left(\mathbf{g} + \mathbf{R}_{\mathrm{cde}}(t_{\mathrm{last}} + s)\,\mathbf{f}_b\right)\mathrm{d}s\,\mathrm{d}u.
\end{equation}

The gliding trajectory is then mixed with simple constant-velocity candidates, each weighted by how well it has tracked the recent healthy motion.
During the outage, both translational and rotational covariance grow smoothly with $\tau$, and we cut off gliding at a hard horizon $\tau \le \tau_{\max}$, so open-loop drift cannot run forever.
When external sensing returns, the enlarged covariance hands the weight back to the front end, and the estimate settles onto the observations without any trajectory jump.

\noindent\textbf{Nonlinear adaptation and running asynchronously.}
For nonlinear sliding-window backends such as LiDAR bundle adjustment, the prior enters as a soft relative-rotation constraint with a Welsch robust kernel, and the strength of the local geometry caps its weight, measured through the Hessian spectrum. Both choices guard against a specific failure.

The Welsch kernel down-weights residuals monotonically as they grow, so outliers beyond the kernel scale cannot dominate the update, and the resulting cost stays bounded and smooth. The robust cost is, however, non-convex: it can introduce spurious local minima. We therefore initialize each optimization from the filter prediction, which in practice steers the solver away from poor minima.

The weight keeps the prior in a supporting role, so it never overrides the front end in well-structured scenes, where the front end alone is already reliable.
On the scheduling side, the Neural CDE runs in its own thread on past states ($t \le t_{k-1}$) and never blocks the front end.

\subsubsection*{Experimental setup}
\begin{figure}
    \centering
    \includegraphics[width=0.8\linewidth]{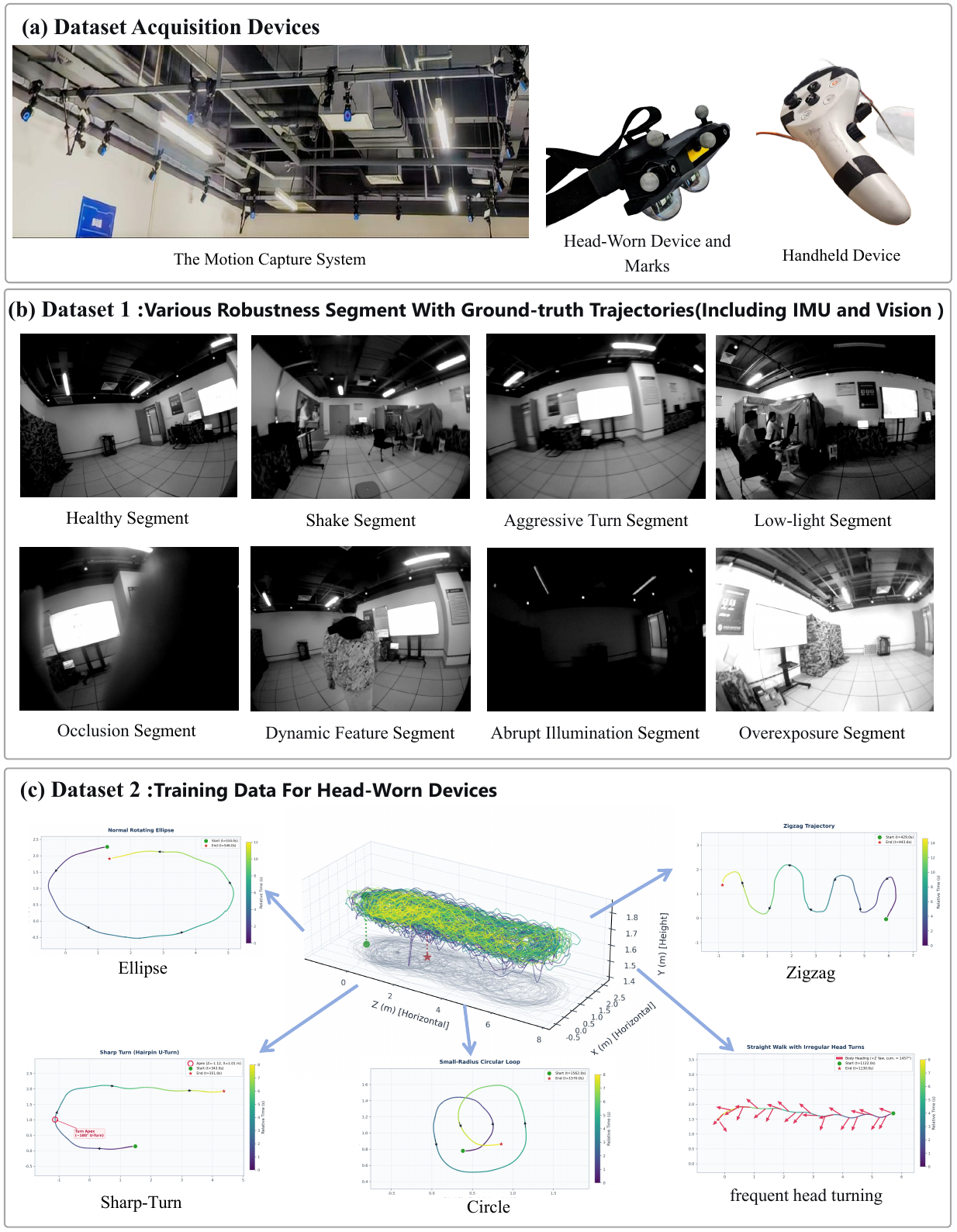}
\caption{\textbf{In-house data acquisition.}
(\textbf{a}) Acquisition devices: an optical motion capture system for ground-truth trajectories, together with a head-worn device and a handheld device instrumented with an IMU and a camera.
(\textbf{b}) Dataset 1: 
Robustness segments recorded with ground-truth trajectories, covering a healthy segment and seven degraded conditions (shake, aggressive turns, low light, occlusion, dynamic features, abrupt illumination change, and overexposure) freely combined into twelve scenarios. 
%robustness segments recorded with ground-truth trajectories, covering a healthy segment and seven degraded conditions (shake, aggressive turns, low light, occlusion, dynamic features, abrupt illumination change, and overexposure).
(\textbf{c}) Dataset 2: Training data recorded with the head-worn device, covering diverse head-motion patterns (ellipse, zigzag, circle, sharp turns, and frequent head turning).}
\label{fig:datasets}
\end{figure}

\textbf{Datasets and front ends.} We evaluated MotionShield on five public benchmarks: EuRoC~\cite{burri2016euroc}, UZH-FPV~\cite{delmerico2018benchmark, delmerico2019uzhfpv}, M3DGR~\cite{zhang2025m3dgr}, SubT-MRS~\cite{zhao2024subtmrs}, and ANYmal~\cite{zhao2024subtmrs}. In addition, we collected two in-house datasets with an optical motion capture system (Fig.~\ref{fig:datasets}): one with ground-truth trajectories and synchronized IMU and vision data under a healthy condition and seven degraded conditions (shake, aggressive turns, low light, occlusion, dynamic features, abrupt illumination change, and overexposure), and one recorded with a head-worn device for training, covering diverse head-motion patterns (ellipse, zigzag, circle, sharp turns, and frequent head turning). The module was integrated into nine front-end algorithms spanning pure inertial (AirIO)~\cite{qiu2025airio}, vision-only (ORB-SLAM2)~\cite{murartal2017orbslam2}, visual-inertial (OpenVINS, UL-VIO)~\cite{geneva2020openvins, park2024ulvio}, LiDAR-inertial (LIO-SAM, FAST-LIO2, Point-LIO, BALM2.0)~\cite{shan2020liosam, xu2022fastlio2, he2023pointlio, liu2023balm2}, and LiDAR-visual-inertial (FAST-LIVO2)~\cite{zheng2025fastlivo2} sensing.

\textbf{Protocols and configurations.} We tested three regimes: partial degradation, complete exteroceptive loss, and total sensor failure. Degradation was applied through natural and artificial occlusion and reduced image quality on EuRoC, SubT-MRS, and M3DGR, and through complete sensory blackout in the outage benchmarks. The gate used the default configuration ($k=11.34$, the 99\% quantile of $\chi^2(3)$)~\cite{mehra1970adaptive} unless stated otherwise; tuned configurations are marked in Table~\ref{tab:plugplay}. Field tests on wearable devices, unmanned ground vehicles, and cars covered up to 100~km and 3~hours.
 
% \textbf{Implementation.} xxxxxx

\subsubsection*{Statistical analysis}
Estimated trajectories are synchronized with ground truth over their overlapping time span and aligned with rigid, scale-free $SE(3)$ Umeyama alignment \cite{umeyama1991alignment}; orientation error is measured by the $SO(3)$ geodesic distance $d_{\mathrm{geo}}$ after this global alignment \cite{huynh2009rotation}.
Accuracy is reported as ATE RMSE and $SO(3)$ rotation RMSE across the nominal, degraded, and outage regimes (Tables~\ref{tab:plugplay}, \ref{tab:recovery}, and~\ref{tab:outage}) \cite{sturm2012benchmark}.
For the outage benchmarks, alignment is fitted on nominal frames only, and drift within each outage window is measured from the last healthy anchor frame (Table~\ref{tab:outage}).
Covariance consistency is evaluated with ANEES (ideal value three) and empirical coverage within multivariate $\chi^2(3)$ confidence regions (Table~\ref{tab:abl_gating}).
Relative gains are percentage RMSE reductions over the standalone front end, and gated or failed runs are kept in the statistics rather than excluded after the fact.
We compute 95\% confidence intervals for paired frame-level gains via moving-block bootstrap resampling and report repeated runs as the mean over four runs.
Steady-state inference and blocking latencies are profiled after compilation warmup at batch size one and summarized by mean, median, 95th, and 99th percentiles (Table~\ref{tab:cost}).

\clearpage

% \bibliography{ref}
% \bibliographystyle{sciencemag}

\end{document}